\documentclass[journal]{IEEEtran}
\usepackage{graphicx}
\usepackage{amsmath,amssymb}
\usepackage{dsfont}  
\usepackage{booktabs}
\usepackage{multirow}
\usepackage{array}
\usepackage[table]{xcolor}
\usepackage{tikz}
\usetikzlibrary{positioning,arrows.meta,fit,backgrounds,calc}
\usepackage{pgfplots}
\pgfplotsset{compat=1.17}
\usepackage{microtype}
\usepackage{caption}
\usepackage[numbers,sort&compress]{natbib}
\definecolor{cvprblue}{rgb}{0.21,0.49,0.74}
\usepackage[breaklinks,colorlinks,allcolors=cvprblue]{hyperref}
\usepackage{balance}
\usepackage{etoolbox}
\makeatletter
\patchcmd{\abstract}{---}{-}{}{}\patchcmd{\abstract}{---}{-}{}{}\patchcmd{\abstract}{---}{-}{}{}
\patchcmd{\IEEEkeywords}{---}{-}{}{}\patchcmd{\IEEEkeywords}{---}{-}{}{}\patchcmd{\IEEEkeywords}{---}{-}{}{}\patchcmd{\IEEEkeywords}{---}{-}{}{}
\makeatother

\newcommand{\Mone}{IITP\_CV}
\newcommand{\Mtwo}{iitpcvgrp17}

\newcommand{\mchin}{\mathrm{chin}}
\newcommand{\MHA}{\mathrm{MHA}}
\newcommand{\LN}{\mathrm{LN}}

\title{IIT Patna at ``\textit{ICMI 2026 Grand Challenge on Cross-Cultural Misogynistic Meme Detection (CC-MMD)}"}

\author{Venkata Bhuvan Kosuru, Vishnu Vardhini Allam, Kavya Jalumuru, Vasavi Gompa, Sravya Reddy Kalusani, \\ Sai Bhaskari Guru, Bibek Das, Raj Raunak Kumar, Kumari Priya, Utsav Kumar Nareti, Saba Akram, Chandranath Adak\\
Dept. of CSE, Indian Institute of Technology Patna, India-801106\\
{\footnotesize \{bibek\_2422cs27, raj\_2522cs09, utsav\_2221cs28\}@iitp.ac.in}
}

\begin{document}
\maketitle


\begin{abstract}
Misogynistic memes convey harm through the interplay of image and text, and whether a meme is perceived as misogynistic depends on the cultural background of the viewer. The ICMI 2026 CC-MMD Grand Challenge evaluates this setting on Tamil, Malayalam, Chinese, and English memes annotated from Indian, Chinese, and Irish cultural perspectives. Task A evaluates single-culture prediction from one selected perspective, while Task B evaluates cross-cultural prediction of all available perspectives; both are ranked by Macro-F1. The challenge had 70 participating teams, of which 29 submitted 60 valid runs. IITP\_CV ranked 1st on the Chinese-perspective Task A leaderboards for Tamil, Malayalam, and English, 4th of 6 on Chinese (original culture) with 0.886 Macro-F1, and its Task B entry IITP\_CV11 ranked 8th of 17 on English with 0.717 Macro-F1. iitpcvgrp17 ranked 1st on the Chinese partition from the Indian perspective in Task A. This paper presents the methods of IITP\_CV and iitpcvgrp17. IITP\_CV11 and iitpcvgrp17 pair a CLIP image encoder with XLM-RoBERTa and fuse the two modalities with bidirectional cross-modal attention conditioned on a learned culture embedding, while the IITP\_CV Task A model combines EfficientNet-B2 and XLM-RoBERTa through cross-attention and gated fusion. IITP\_CV11 predicts all perspectives with three jointly trained heads, while iitpcvgrp17 adds R-Drop, weight averaging, and a cross-lingual proxy training set for the Chinese partition. The results show that culture-conditioned multimodal models with multilingual text encoders are effective for culture-aware misogyny detection.
\end{abstract}


\section{Introduction}
\label{sec:intro}

Online misogyny increasingly spreads through memes, where an image and an overlaid text jointly convey humour, sarcasm, or hostility, so that neither modality alone reveals the intent~\cite{kiela2020hateful,fersini2022mami}. The judgement is also culturally grounded: a meme that one community perceives as harmful may be read as benign in another, and moderation models trained in a single cultural context transfer poorly to others. The ICMI~2026 CC-MMD Grand Challenge~\cite{ccmmd2026} addresses this by annotating Tamil, Malayalam, Chinese, and English memes from Indian, Chinese, and Irish perspectives and evaluating both single-culture (Task A) and cross-cultural (Task B) prediction. This paper presents two top-ranked IIT Patna entries. \Mone{} uses CLIP ViT-L/14~\cite{radford2021clip} and XLM-RoBERTa-Large~\cite{conneau2020xlmr} with three jointly trained perspective heads for Task B (submitted as IITP\_CV11), and an EfficientNet-B2~\cite{tan2019efficientnet} gated-fusion model for Task A, while \Mtwo{} uses CLIP ViT-B/32 and XLM-RoBERTa-Large with a single culture-conditioned head and cross-lingual data transfer for the Chinese partition.

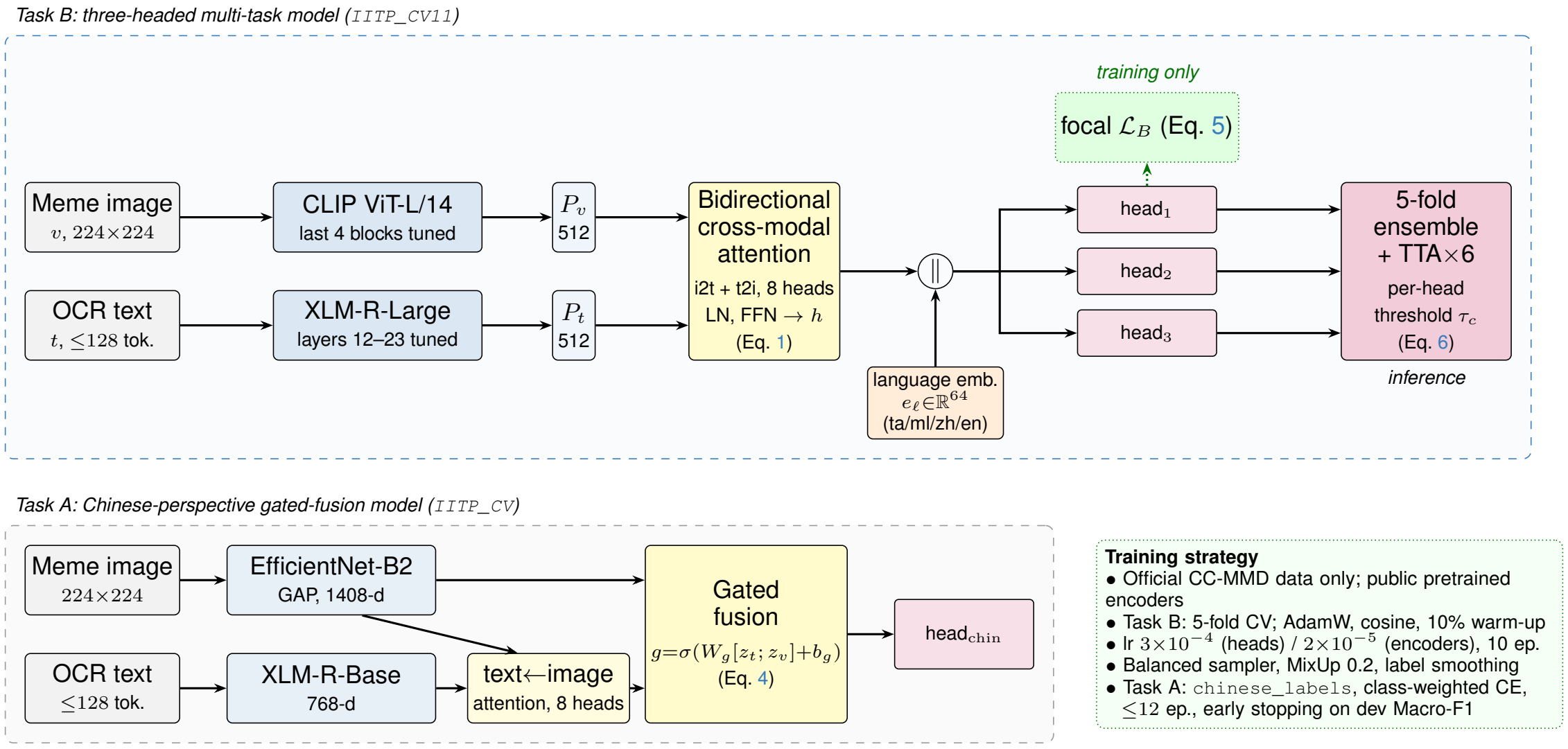
\begin{figure*}[!t]
\centering
\resizebox{0.82\linewidth}{!}{%
\begin{tikzpicture}[
  font=\sffamily\small, node distance=2.5mm and 5mm,
  blk/.style={draw, rounded corners=2pt, minimum height=9mm, inner sep=2pt, align=center, fill=#1},
  blk/.default=white,
  enc/.style={draw, rounded corners=2pt, minimum height=9mm, minimum width=27mm, inner sep=2pt, align=center, fill=#1},
  hd/.style={draw, rounded corners=1.5pt, minimum height=6mm, minimum width=18mm, inner sep=1.5pt, align=center, fill=purple!12, font=\sffamily\scriptsize},
  arr/.style={-{Stealth[length=1.6mm]}, thick},
  trn/.style={-{Stealth[length=1.6mm]}, thick, densely dotted, draw=green!45!black},
  lbl/.style={font=\sffamily\scriptsize\itshape}]
\node[blk=gray!10, minimum width=20mm] (img) at (0, 7mm) {Meme image\\{\scriptsize $v$, $224{\times}224$}};
\node[blk=gray!10, minimum width=20mm] (txt) at (0,-7mm) {OCR text\\{\scriptsize $t$, ${\le}128$ tok.}};
\node[enc=cvprblue!18, right=12mm of img] (ev) {CLIP ViT-L/14\\{\scriptsize last 4 blocks tuned}};
\node[enc=cvprblue!18, right=12mm of txt] (et) {XLM-R-Large\\{\scriptsize layers 12--23 tuned}};
\node[blk=cvprblue!8, right=9mm of ev] (pv) {$P_v$\\{\scriptsize 512}};
\node[blk=cvprblue!8, right=9mm of et] (pt) {$P_t$\\{\scriptsize 512}};
\node[blk=yellow!25, minimum height=23mm, anchor=west] (cma) at ($(pv.east)!0.5!(pt.east)+(12mm,0)$) {Bidirectional\\cross-modal\\attention\\[2pt]{\scriptsize i2t + t2i, 8 heads}\\{\scriptsize LN, FFN $\to h$}\\{\scriptsize (Eq.~\ref{eq:cma})}};
\node[draw, circle, inner sep=1pt, right=10mm of cma] (cat) {$\Vert$};
\node[blk=orange!15, below=10mm of cat, font=\sffamily\scriptsize] (cul) {language emb.\\$e_\ell{\in}\mathbb{R}^{64}$\\(ta/ml/zh/en)};
\node[hd, right=16mm of cat, yshift=8mm] (h1) {head$_1$};
\node[hd, right=16mm of cat] (h2) {head$_2$};
\node[hd, right=16mm of cat, yshift=-8mm] (h3) {head$_3$};
\node[blk=purple!20, minimum height=23mm, minimum width=22mm, right=16mm of h2] (inf) {5-fold\\ensemble\\+ TTA$\times$6\\[2pt]{\scriptsize per-head}\\{\scriptsize threshold $\tau_c$}\\{\scriptsize (Eq.~\ref{eq:thr})}};
\node[blk=green!12, densely dotted, draw=green!45!black, above=3mm of h1] (lossB) {focal $\mathcal{L}_{B}$ (Eq.~\ref{eq:m1loss})};
\draw[arr] (img)--(ev); \draw[arr] (txt)--(et);
\draw[arr] (ev)--(pv); \draw[arr] (et)--(pt);
\draw[arr] (pv.east) -- (pv.east -| cma.west);
\draw[arr] (pt.east) -- (pt.east -| cma.west);
\draw[arr] (cma)--(cat); \draw[arr] (cul)--(cat);
\foreach \h in {h1,h2,h3}{\draw[arr] (cat.east) -- ++(6mm,0) |- (\h.west); \draw[arr] (\h.east) -- (\h.east -| inf.west);}
\draw[trn] (h1.north) -- (lossB.south);
\node[lbl, text=green!45!black, above=0mm of lossB] (trlbl) {training only};
\node[lbl, below=0mm of inf] {inference};
\begin{scope}[on background layer]
\node[draw=cvprblue, dashed, rounded corners=3pt, fill=cvprblue!3, inner sep=2.5mm, fit=(img)(txt)(cma)(cul)(inf)(lossB)(trlbl)] (boxB) {};
\end{scope}
\node[lbl, anchor=south west] at (boxB.north west) {Task B: three-headed multi-task model (\texttt{IITP\_CV11})};
\node[blk=gray!10, minimum width=20mm] (imgA) at (0,-40mm) {Meme image\\{\scriptsize $224{\times}224$}};
\node[blk=gray!10, minimum width=20mm] (txtA) at (0,-54mm) {OCR text\\{\scriptsize ${\le}128$ tok.}};
\node[enc=cvprblue!12, right=6mm of imgA] (evA) {EfficientNet-B2\\{\scriptsize GAP, 1408-d}};
\node[enc=cvprblue!12, right=6mm of txtA] (etA) {XLM-R-Base\\{\scriptsize 768-d}};
\node[blk=yellow!15, right=4mm of etA] (xa) {text$\leftarrow$image\\{\scriptsize attention, 8 heads}};
\node[blk=yellow!25, minimum height=23mm, anchor=west] (gate) at ($(evA.east)!0.5!(etA.east)+(27mm,0)$) {Gated\\fusion\\[2pt]{\scriptsize $g{=}\sigma(W_g[z_t;z_v]{+}b_g)$}\\{\scriptsize (Eq.~\ref{eq:gate})}};
\node[hd, right=6mm of gate, minimum height=9mm] (hA) {head$_{\mchin}$};
\draw[arr] (imgA)--(evA); \draw[arr] (txtA)--(etA); \draw[arr] (etA)--(xa);
\draw[arr] (evA.east) -- (evA.east -| gate.west);
\draw[arr] (xa.east) -- (xa.east -| gate.west);
\draw[arr] (evA.south) ++(4mm,0) -- ($(xa.north)+(-4mm,0)$);
\draw[arr] (gate)--(hA);
\node[draw=green!45!black, densely dotted, rounded corners=3pt, fill=green!4, align=left, font=\sffamily\scriptsize, anchor=west, text width=58mm] (tsbox) at ($(hA.east)+(8mm,0)$)
{\textbf{Training strategy}\\
$\bullet$ Official CC-MMD data only; public pretrained encoders\\
$\bullet$ Task B: 5-fold CV; AdamW, cosine, 10\% warm-up\\
$\bullet$ lr $3{\times}10^{-4}$ (heads) / $2{\times}10^{-5}$ (encoders), 10 ep.\\
$\bullet$ Balanced sampler, MixUp 0.2, label smoothing\\
$\bullet$ Task A: \texttt{chinese\_labels}, class-weighted CE,\\
\hspace*{2mm}${\le}12$ ep., early stopping on dev Macro-F1};
\begin{scope}[on background layer]
\node[draw=black!40, dashed, rounded corners=3pt, fill=black!2, inner sep=2.5mm, fit=(imgA)(txtA)(gate)(hA)] (boxA) {};
\end{scope}
\node[lbl, anchor=south west] at (boxA.north west) {Task A: Chinese-perspective gated-fusion model (\texttt{IITP\_CV})};
\end{tikzpicture}}
\caption{\textbf{\Mone{} and IITP\_CV11}: Task B fuses CLIP and XLM-RoBERTa by cross-modal attention with three perspective heads; Task A uses gated fusion. $\Vert$: concatenation; i2t/t2i: image-to-text/text-to-image attention; TTA: test-time augmentation}
\label{fig:m1}
\end{figure*}

\begin{figure*}[!t]
\centering
\resizebox{0.82\linewidth}{!}{%
\begin{tikzpicture}[
  font=\sffamily\small, node distance=2.5mm and 5mm,
  blk/.style={draw, rounded corners=2pt, minimum height=9mm, inner sep=2pt, align=center, fill=#1},
  blk/.default=white,
  enc/.style={draw, rounded corners=2pt, minimum height=9mm, minimum width=27mm, inner sep=2pt, align=center, fill=#1},
  arr/.style={-{Stealth[length=1.6mm]}, thick},
  trn/.style={-{Stealth[length=1.6mm]}, thick, densely dotted, draw=green!45!black},
  lbl/.style={font=\sffamily\scriptsize\itshape}]
\node[blk=gray!10, minimum width=20mm] (img) at (0, 7mm) {Meme image\\{\scriptsize $v$, $224{\times}224$}};
\node[blk=gray!10, minimum width=20mm] (txt) at (0,-7mm) {OCR text\\{\scriptsize $t$, ${\le}160$ tok.}};
\node[enc=cvprblue!18, right=6mm of img] (ev) {CLIP ViT-B/32\\{\scriptsize last 8 blocks tuned, 512-d}};
\node[enc=cvprblue!18, right=6mm of txt] (et) {XLM-R-Large\\{\scriptsize layers 12--23 tuned}};
\node[blk=cvprblue!8, right=4mm of et] (pool) {$0.6\,$CLS\\$+\,0.4\,$mean\\{\scriptsize (Eq.~\ref{eq:m2text})}};
\node[blk=cvprblue!8] (pv) at (pool |- ev) {$P_v$\\{\scriptsize 512}};
\node[blk=cvprblue!8, right=4mm of pool] (pt) {$P_t$\\{\scriptsize 512}};
\node[blk=yellow!25, minimum height=23mm, anchor=west] (cma) at ($(pt.east |- ev)!0.5!(pt.east)+(6mm,0)$) {Bidirectional\\cross-modal\\attention\\[2pt]{\scriptsize (Eq.~\ref{eq:cma})}};
\node[draw, circle, inner sep=1pt, right=5mm of cma] (cat) {$\Vert$};
\node[blk=orange!15, below=10mm of cat, font=\sffamily\scriptsize] (cul) {culture emb.\\$e_s{\in}\mathbb{R}^{32}$\\(Ind./Chn./West.)};
\node[blk=purple!12, minimum height=23mm, right=6mm of cat] (mlp) {LN\\MLP\\{\scriptsize $544{\to}256$}\\{\scriptsize ${\to}128{\to}2$}\\{\scriptsize GELU, drop .25}};
\node[blk=purple!20, minimum height=23mm, right=6mm of mlp] (inf) {5-fold\\ensemble\\+ TTA$\times$6\\[2pt]{\scriptsize $\tau{=}0.5$}\\{\scriptsize + pseudo-labels}};
\node[blk=green!12, densely dotted, draw=green!45!black, below=4mm of pool] (aux) {aux.\ text head\\{\scriptsize $\to p^{\mathrm{aux}}$, weight 0.3}};
\draw[arr] (img)--(ev); \draw[arr] (txt)--(et);
\draw[arr] (ev)--(pv); \draw[arr] (et)--(pool); \draw[arr] (pool)--(pt);
\draw[arr] (pv.east) -- (pv.east -| cma.west);
\draw[arr] (pt.east) -- (pt.east -| cma.west);
\draw[arr] (cma)--(cat); \draw[arr] (cul)--(cat);
\draw[arr] (cat)--(mlp); \draw[arr] (mlp)--(inf);
\draw[trn] (pool.south)--(aux.north);
\node[lbl, text=green!45!black, below=0mm of aux] (trlbl) {training only};
\node[lbl, below=0mm of inf] {inference};
\begin{scope}[on background layer]
\node[draw=cvprblue, dashed, rounded corners=3pt, fill=cvprblue!3, inner sep=2.5mm, fit=(img)(txt)(cma)(cul)(inf)(aux)(trlbl)] (box) {};
\end{scope}
\node[lbl, anchor=south west] at (box.north west) {Culture-conditioned single-head model (\texttt{iitpcvgrp17})};
\end{tikzpicture}}
\caption{\textbf{\Mtwo{}}: CLIP and XLM-RoBERTa fused by cross-modal attention, with a culture embedding and an auxiliary text head; symbols as in Fig.~\ref{fig:m1}}
\label{fig:m2}
\end{figure*}
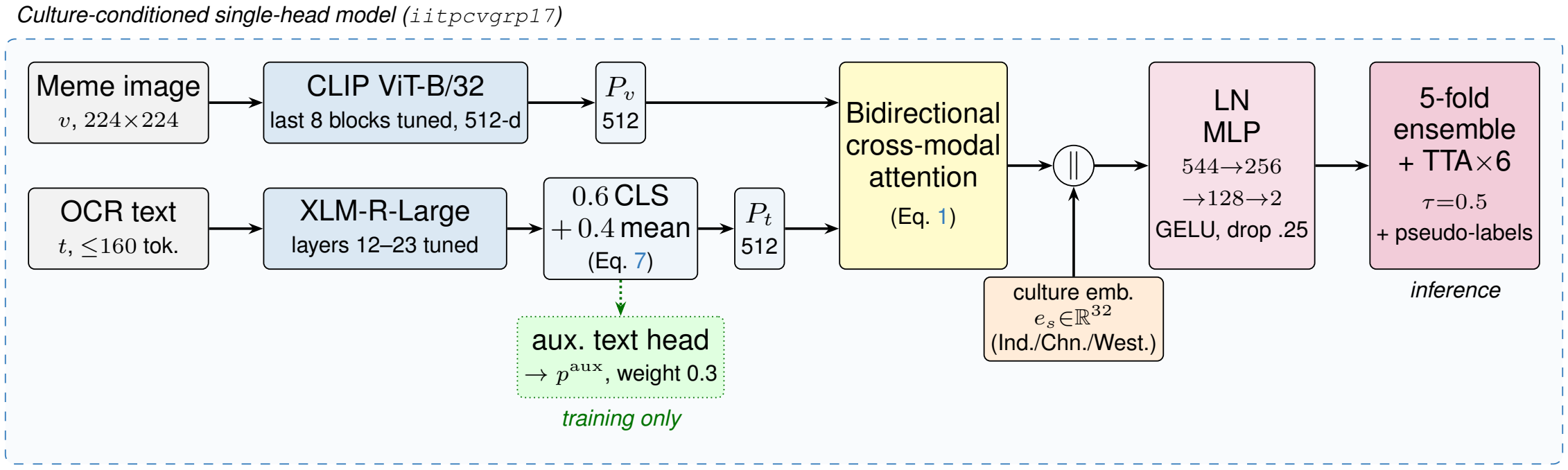


\section{Methodology}
\label{sec:method}

\textbf{Task formulation:} Each meme $m{=}(v,t)$ consists of an image $v$ and its OCR transcription $t$ in language $\ell{\in}\{\mathrm{ta},\mathrm{ml},\mathrm{zh},\mathrm{en}\}$. As defined by the organisers~\cite{ccmmd2026}, it carries binary labels $y^{(c)}{\in}\{0,1\}$ (1 = misogynistic) for the perspectives $c{\in}C_m{\subseteq}\{\mathrm{Indian},\mathrm{Chinese},\mathrm{Irish}\}$ annotated for $m$, where Irish annotators represent the Western perspective and one perspective may be the source culture. A classifier $f_c$ gives the probability $\hat p^{(c)}{=}f_c(v,t)$ and the prediction $\hat y^{(c)}{=}\mathds{1}[\hat p^{(c)}{\ge}\tau_c]$, with indicator function $\mathds{1}[\cdot]$ and decision threshold $\tau_c$. Task A predicts $\hat y^{(c)}$ for one selected perspective, and Task B predicts $\{\hat y^{(c)}:c{\in}C_m\}$. IITP\_CV11 and \Mtwo{} share a dual-encoder design that encodes the two modalities as
$z_v{=}P_v(E_v(v))$ and $z_t{=}P_t(E_t(t))$, with $z_v,z_t{\in}\mathbb{R}^{d}$, where $E_v$ (CLIP) and $E_t$ (XLM-RoBERTa) return pooled image and text features and $P_v,P_t$ are learnable projections to a shared space of size $d{=}512$. The projections are fused by bidirectional cross-modal attention:
\begin{equation}
\begin{aligned}
a_v&=\LN\!\left(z_v+\MHA(z_v,z_t,z_t)\right),\\
a_t&=\LN\!\left(z_t+\MHA(z_t,z_v,z_v)\right),\\
h&=\mathrm{FFN}\!\left([a_v;a_t]\right)\in\mathbb{R}^{d},
\end{aligned}
\label{eq:cma}
\end{equation}
where $\MHA(Q,K,V)$ is 8-head multi-head attention (MHA) over queries $Q$, keys $K$, and values $V$, $a_v$ and $a_t$ are the image and text features attended to the other modality, $\LN$ is layer normalisation, $\mathrm{FFN}$ is a feed-forward network, $[\cdot;\cdot]$ is concatenation, and $h$ is the fused representation, to which a learnable conditioning embedding is appended before classification. The \Mone{} Task A model instead uses EfficientNet-B2 with XLM-RoBERTa-Base and gated fusion (Sec.~\ref{sec:m1}). IITP\_CV11 and \Mtwo{} train with a label-smoothed focal loss~\cite{lin2017focal}:
\begin{equation}
\mathcal{L}_{\mathrm{F}}(p,y)=-\textstyle\sum_{j\in\{0,1\}}\tilde y_j\,\alpha_j\,(1-p_j)^{\gamma}\log p_j,
\label{eq:focal}
\end{equation}
where $p{=}(p_0,p_1)$ is the predicted class-probability vector for true label $y$, $\tilde y_j{=}(1{-}\epsilon)\mathds{1}[j{=}y]{+}\epsilon/2$ is the smoothed target with $\epsilon{=}0.05$, $\alpha_1{=}\alpha{=}0.75$ and $\alpha_0{=}1{-}\alpha$ are the class-balancing weights, and $\gamma{=}2$ is the focusing parameter.


\subsection{\Mone{}: Multi-Head Cross-Modal Fusion}
\label{sec:m1}

\textbf{Task B model:}
The Task B entry (IITP\_CV11) uses CLIP ViT-L/14 (768-d) with only its last four residual blocks fine-tuned, and XLM-RoBERTa-Large (1024-d) with layers 12--23 fine-tuned and a maximum of 128 tokens. The two features are fused by Eq.~\ref{eq:cma}, and a language embedding $e_\ell{\in}\mathbb{R}^{64}$, indexed by the source language $\ell$, is appended to $h$, giving a 576-d input to three independent linear heads:
\begin{equation}
\hat p_k=\mathrm{softmax}\!\left(W_k[h;e_\ell]+b_k\right)_1,\qquad k\in\{1,2,3\},
\label{eq:heads}
\end{equation}
where $W_k{\in}\mathbb{R}^{2\times576}$ and $b_k{\in}\mathbb{R}^{2}$ are the weights and bias of head$_k$ and the subscript 1 selects the misogynistic class; $\hat p^{(c)}{=}\hat p_k$ for the head $k$ mapped to perspective $c$ in Table~\ref{tab:heads}. The heads jointly predict the three label columns of each partition; head$_1$ always predicts the source-culture label, which for English is trained but not evaluated. Table~\ref{tab:heads} gives the mapping.

\begin{table}[!t]
\centering
\footnotesize
\setlength{\tabcolsep}{3pt}
\begin{tabular}{@{}lcccc@{}}
\toprule
Head & Tamil & Malayalam & Chinese & English \\
\midrule
head$_1$ & Indian$^{s}$ & Indian$^{s}$ & Chinese$^{s}$ & Western$^{s\dagger}$ \\
head$_2$ & Irish & Irish & Indian & Indian \\
head$_3$ & Chinese & Chinese & Irish & Chinese \\
\midrule
Evaluated & \multicolumn{2}{c}{Ind., Irish, Chn.} & Chn., Ind., Irish & Ind., Chn. \\
\bottomrule
\end{tabular}
\caption{IITP\_CV11 head-to-label mapping, following the label-column order in the team report, and official targets~\cite{ccmmd2026}. $^{s}$: source; $^{\dagger}$: not a target.}
\label{tab:heads}
\end{table}

\textbf{Task A model:}
For Task A, \Mone{} trains a separate lightweight model for the Chinese perspective. EfficientNet-B2 (1408-d) encodes the image and XLM-RoBERTa-Base (768-d) encodes the text; here $E_t(t){\in}\mathbb{R}^{T\times768}$ denotes the token embeddings, which are first enriched by 8-head attention over the image feature, $\tilde u_t{=}\MHA(E_t(t),\bar z_v,\bar z_v)$, where $\bar z_v{=}\bar P_v(E_v(v))$ projects the image feature to 768-d. After pooling $\tilde u_t$, the features $z_v{=}P_v(E_v(v))$ and $z_t{=}P_t(\tilde u_t)$, both in $\mathbb{R}^{512}$, are combined by a sigmoid gate:
\begin{equation}
g=\sigma\!\left(W_g[z_t;z_v]+b_g\right),\qquad
h_A=g\odot z_t+(1-g)\odot z_v,
\label{eq:gate}
\end{equation}
where $\sigma$ is the sigmoid function, $W_g{\in}\mathbb{R}^{512\times1024}$ and $b_g{\in}\mathbb{R}^{512}$ are the gate weights and bias, $g{\in}\mathbb{R}^{512}$ is the gate, $\odot$ is element-wise multiplication (with $1{-}g$ taken element-wise), and $h_A$ is the fused feature fed to a linear head for the Chinese perspective (head$_{\mathrm{chin}}$ in Fig.~\ref{fig:m1}); $g$ lets the model rely more on text or image depending on the meme. The model is trained on the \texttt{chinese\_labels} column of the Tamil, Malayalam, and English partitions and \texttt{original\_culture} for Chinese.

\textbf{Training and inference:}
The Task B model is trained with 5-fold stratified cross-validation using a weighted multi-task focal loss:
\begin{equation}
\mathcal{L}_{B}=\mathcal{L}_{\mathrm{F}}^{(1)}+0.7\,\mathcal{L}_{\mathrm{F}}^{(2)}+0.7\,\mathcal{L}_{\mathrm{F}}^{(3)},
\label{eq:m1loss}
\end{equation}
where $\mathcal{L}_{\mathrm{F}}^{(k)}$ is Eq.~\ref{eq:focal} applied to head$_k$, $k{\in}\{1,2,3\}$, and is skipped when that label is unavailable. Optimisation settings are listed in Table~\ref{tab:impl}; a class-balanced sampler and MixUp with $\lambda{\sim}\mathrm{Beta}(\beta,\beta)$, $\beta{=}0.2$, are applied. At inference, the five fold models are averaged over six test-time augmentation (TTA) passes with random crops, flips, and colour jitter, and a per-perspective decision threshold is selected on out-of-fold (OOF) predictions:
\begin{equation}
\tau_c=\arg\max_{\tau\in[0.15,\,0.85]}\mathrm{F1}_{\mathrm{macro}}^{\mathrm{OOF}}\!\left(\mathds{1}[\hat p^{(c)}\ge\tau],\,y^{(c)}\right),
\label{eq:thr}
\end{equation}
where $\tau$ is a candidate threshold and $\mathrm{F1}_{\mathrm{macro}}^{\mathrm{OOF}}$ is the Macro-F1 over OOF predictions. The Task A model is trained with class-weighted cross-entropy and early stopping.

\subsection{\Mtwo{}: Culture-Conditioned Cross-Modal Attention}
\label{sec:m2}

\textbf{Encoders:}
\Mtwo{} uses CLIP ViT-B/32 (512-d) with its last eight transformer blocks, projection, and final normalisation fine-tuned, and XLM-RoBERTa-Large (1024-d) with layers 12--23 and the pooler fine-tuned and a maximum of 160 tokens. Because the \texttt{[CLS]} token is noisy for short meme texts, the text feature mixes it with mean pooling over tokens:
\begin{equation}
u_t=0.6\,u_{\mathrm{CLS}}+0.4\,\tfrac{1}{T}\textstyle\sum_{i=1}^{T}u_i\in\mathbb{R}^{1024},
\label{eq:m2text}
\end{equation}
where $u_{\mathrm{CLS}}$ is the \texttt{[CLS]} embedding and $u_i$ the $i$-th of $T$ token embeddings; $z_t{=}P_t(u_t)$ projects the pooled feature $u_t$.

\textbf{Culture-conditioned classifier:}
With $z_v{=}P_v(E_v(v))$, both features are fused by Eq.~\ref{eq:cma}. A learnable culture embedding $e_s{\in}\mathbb{R}^{32}$, indexed by the culture $s$ of the meme's partition (Indian, Chinese, or Western), is appended to $h$, and the 544-d vector passes through layer normalisation and a $544{\to}256{\to}128{\to}2$ MLP with GELU and dropout 0.25, giving $p{=}\mathrm{softmax}(\mathrm{MLP}(\LN([h;e_s])))$. An auxiliary text-only head on $u_t$ gives $p^{\mathrm{aux}}$ and supervises the text encoder directly.

\textbf{Chinese training data:}
Instead of a native Chinese training split, \Mtwo{} builds a proxy set by sampling up to 300 class-stratified examples from each of the Tamil, Malayalam, and English training sets, re-tagging them with the Chinese culture index, and combining them with the 170 labelled Chinese development memes (about 1{,}070 examples in total).

\textbf{Training strategy:}
The training objective combines the multimodal and auxiliary focal losses with R-Drop~\cite{liang2021rdrop}:
\begin{equation}
\begin{gathered}
\mathcal{L}=\mathcal{L}_{\mathrm{F}}(p,y)+0.3\,\mathcal{L}_{\mathrm{F}}(p^{\mathrm{aux}},y)+0.04\,\mathcal{L}_{\mathrm{RD}},\\
\mathcal{L}_{\mathrm{RD}}=\tfrac{1}{2}\left[\mathrm{KL}(p'\Vert p'')+\mathrm{KL}(p''\Vert p')\right],
\end{gathered}
\label{eq:m2loss}
\end{equation}
where $y$ is the label of the target perspective, $\mathrm{KL}$ is the Kullback--Leibler divergence, and $p',p''$ are the multimodal-head distributions from two forward passes with different dropout masks. Training uses 5-fold stratified cross-validation (3 folds for Chinese) with Table~\ref{tab:impl} settings, MixUp ($\beta{=}0.4$) on image features for the first 10 epochs, Stochastic Weight Averaging~\cite{izmailov2018swa} from epoch 10, and a class-balanced sampler.

During inference, fold models are averaged over six TTA passes (one clean and five with random crop, horizontal flip, and colour jitter), and $\hat y{=}\mathds{1}[\hat p{\ge}0.5]$, where $\hat p$ is the predicted misogyny probability for the single target perspective. Test memes with $\hat p{\ge}0.85$ or $\hat p{\le}0.15$ are added as pseudo-labels for a 5-epoch second round at 30\% of the original learning rates, which is kept only if it improves the mean OOF Macro-F1.

\section{Experimental Setup}
\label{sec:setup}

\textbf{Common protocol:} Both methods use only the official CC-MMD data~\cite{ccmmd2026} with publicly available pretrained encoders. Predictions are evaluated by the organisers on hidden test labels through the \href{https://www.codabench.org/competitions/14187/}{Codabench server}. Macro-F1 is the primary metric and accuracy the secondary one; for Task A it is computed for the selected perspective, and for Task B it is computed per perspective and combined by an unweighted average~\cite{ccmmd2026}. Each language--perspective pair forms a separate Task A leaderboard.

\textbf{Implementation:} Table~\ref{tab:impl} summarises the configurations. \Mone{} and IITP\_CV11 are trained on IIT Patna computational resources, and \Mtwo{} on a single NVIDIA Tesla T4 GPU (16\,GB).

\begin{table*}[!t]
\centering
\scriptsize
\setlength{\tabcolsep}{4pt}
\renewcommand{\arraystretch}{0.95}
\begin{tabular}{@{}l>{\raggedright\arraybackslash}p{0.27\linewidth}>{\raggedright\arraybackslash}p{0.25\linewidth}>{\raggedright\arraybackslash}p{0.30\linewidth}@{}}
\toprule
 & IITP\_CV11 (Task B) & \Mone{} (Task A) & \Mtwo{} (Task A) \\
\midrule
Image encoder & CLIP ViT-L/14, last 4 blocks tuned & EfficientNet-B2 & CLIP ViT-B/32, last 8 blocks tuned \\
Text encoder & XLM-R-Large, layers 12--23, 128 tok. & XLM-R-Base, 128 tok. & XLM-R-Large, layers 12--23, 160 tok.; Eq.~\ref{eq:m2text} \\
Fusion & Cross-modal attn.\ (Eq.~\ref{eq:cma}) & Gated fusion (Eq.~\ref{eq:gate}) & Cross-modal attn.\ (Eq.~\ref{eq:cma}) \\
Culture cond. & $e_\ell{\in}\mathbb{R}^{64}$, per language & -- & $e_s{\in}\mathbb{R}^{32}$, per culture \\
Heads & 3 (source + two cross-cultural) & 1 (Chinese) & 1 + auxiliary text head \\
Loss & $\mathcal{L}_{B}$ (Eq.~\ref{eq:m1loss}) & Class-weighted CE & Eq.~\ref{eq:m2loss} \\
Optimizer & AdamW, lr $3{\times}10^{-4}$ / $2{\times}10^{-5}$ & AdamW, lr $1{\times}10^{-4}$ / $2{\times}10^{-5}$ & AdamW, lr $5{\times}10^{-4}$ / $1{\times}10^{-5}$ / $5{\times}10^{-6}$ \\
Schedule & 10 ep., eff.\ batch 36, cosine & ${\le}12$ ep., eff.\ batch 32, early stop & ${\le}15$ ep., eff.\ batch 8, early stop, SWA \\
Regularisation & MixUp 0.2, label smoothing & Flip, rotation, jitter, erasing & MixUp 0.4, R-Drop, label smoothing \\
Inference & 5-fold, TTA$\times$6, $\tau_c$ (Eq.~\ref{eq:thr}) & Single model & 5-fold, TTA$\times$6, $\tau{=}0.5$, pseudo-labels \\
\bottomrule
\end{tabular}
\caption{Implementation details. Learning rates: heads / encoders (\Mtwo{}: head / text / image).}
\label{tab:impl}
\end{table*}

\begin{table}[!t]
\centering
\footnotesize
\setlength{\tabcolsep}{3pt}
\begin{tabular}{@{}llrccc@{}}
\toprule
& & & \multicolumn{3}{c}{Misogynistic (\%) by perspective} \\
\cmidrule(l){4-6}
Partition & Source & Memes & Indian & Chinese & Irish/West. \\
\midrule
Tamil     & MDMD~\cite{ponnusamy2024mdmd}         & 1{,}776  & 25.2$^{s}$ & 22.3 & 23.9 \\
Malayalam & MDMD~\cite{ponnusamy2024mdmd}         & 1{,}000  & 40.0$^{s}$ & 35.1 & 34.7 \\
Chinese   & LT-EDI~\cite{chakravarthi2025ltedi}   & 1{,}700  & 19.6 & 29.4$^{s}$ & 23.8 \\
English   & MAMI~\cite{fersini2022mami}           & 10{,}995 & 30.9 & 52.6 & 50.0$^{s\dagger}$ \\
\bottomrule
\end{tabular}
\caption{CC-MMD partitions and label distribution~\cite{ccmmd2026}. $^{s}$: source-culture label; $^{\dagger}$: Western MAMI label, used only for analysis.}
\label{tab:data}
\end{table}


\begin{table}[!t]
\centering
\footnotesize
\setlength{\tabcolsep}{3.2pt}
\begin{tabular}{@{}lllccc@{}}
\toprule
Task & Team & Language / perspective & Acc. & Macro-F1 & Rank \\
\midrule
\multirow{5}{*}{A} & \multirow{4}{*}{\Mone} & Tamil / Chinese      & 0.517 & 0.468 & 1/1 \\
                   &                        & Malayalam / Chinese  & 0.895 & \textbf{0.886} & 1/1 \\
                   &                        & Chinese / Original   & 0.903 & \textbf{0.886} & 4/6 \\
                   &                        & English / Chinese    & 0.895 & \textbf{0.886} & 1/1 \\
\cmidrule(l){2-6}
                   & \Mtwo                  & Chinese / Indian     & 0.615 & 0.529 & 1/1 \\
\midrule
B & IITP\_CV11 & English / Indian + Chinese & 0.725 & \textbf{0.717} & 8/17 \\
\bottomrule
\end{tabular}
\caption{Official top-10 results of our entries~\cite{ccmmd2026}. Rank is position/number of ranked teams on that leaderboard. The Task B entry scores 0.710 (Indian) and 0.723 (Chinese perspective) Macro-F1.}
\label{tab:official}
\end{table}


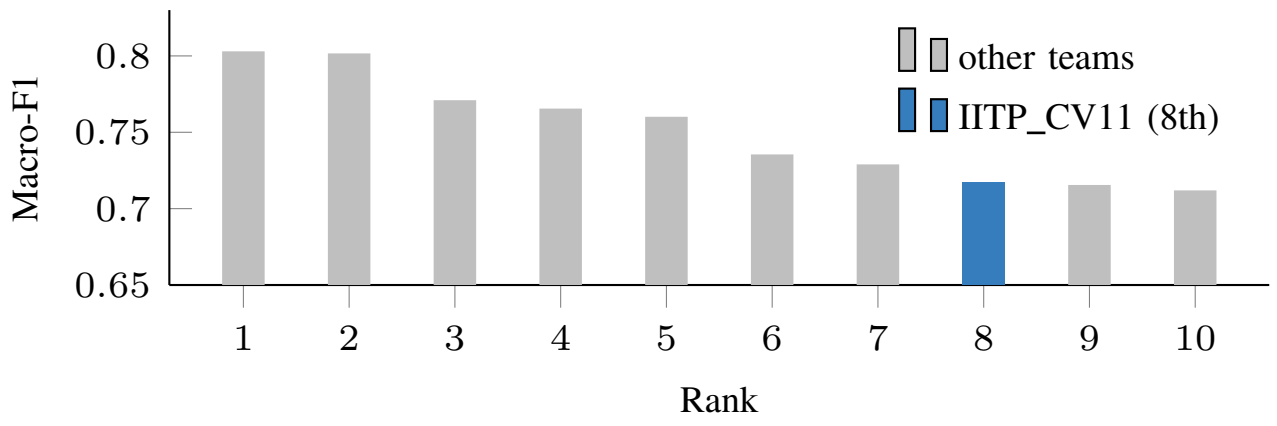
\begin{figure}[!t]
\centering
\begin{tikzpicture}
\begin{axis}[
  width=\linewidth, height=3.4cm,
  ybar, bar width=8pt, bar shift=0pt, ymin=0.65, ymax=0.83,
  xmin=0.3, xmax=10.7,
  xtick={1,...,10}, xticklabel style={font=\scriptsize},
  xlabel={Rank}, xlabel style={font=\scriptsize},
  ytick={0.65,0.70,0.75,0.80},
  ylabel={Macro-F1}, ylabel style={font=\scriptsize},
  yticklabel style={font=\scriptsize, /pgf/number format/fixed, /pgf/number format/precision=2},
  axis lines*=left, enlarge x limits=false,
  legend style={font=\scriptsize, draw=none, at={(0.98,0.98)}, anchor=north east, fill=none},
  legend cell align=left]
\addplot[fill=black!25, draw=none] coordinates {
 (1,0.80300)(2,0.80163)(3,0.77100)(4,0.76550)(5,0.76014)(6,0.73550)(7,0.72897)(9,0.71550)(10,0.71195)};
\addlegendentry{other teams}
\addplot[fill=cvprblue, draw=none] coordinates {(8,0.71683)};
\addlegendentry{IITP\_CV11 (8th)}
\end{axis}
\end{tikzpicture}
\caption{Official English Task B overall Macro-F1 of the top-10 of 17 teams~\cite{ccmmd2026}}
\label{fig:enbar}
\end{figure}


\section{Dataset Analysis}
\label{sec:data}

CC-MMD~\cite{ccmmd2026} contains Tamil and Malayalam memes from MDMD~\cite{ponnusamy2024mdmd}, Chinese memes from the LT-EDI shared task~\cite{chakravarthi2025ltedi}, and English memes from MAMI~\cite{fersini2022mami} (Table~\ref{tab:data}). Each meme has an image, an OCR transcription, and binary misogyny labels: Tamil and Malayalam memes keep their Indian labels and add Chinese and Irish ones, Chinese memes add Indian and Irish labels, and English memes keep their original Western MAMI label, which is used only for analysis, and add Indian and Chinese labels as prediction targets; Irish annotators represent the Western perspective for the Tamil, Malayalam, and Chinese memes. For the newly collected cross-cultural labels, each meme was judged by three annotators per group, using verified English translations for non-English memes, and labels were aggregated by majority vote; Krippendorff's $\alpha$ for these groups ranges from 0.78 to 0.85. Perspectives can disagree considerably: for Malayalam, the pairwise agreement of the Indian source labels with the Chinese and Irish labels is only 0.53--0.55, and on English the Chinese annotators mark 52.6\% of memes as misogynistic against 30.9\% for Indian annotators. Of the 29 submitting teams, 23 entered Task A and 16 Task B. Other IIT Patna top-10 entries in Task A are iitpcvgrp18 (1st of 3, English, Indian perspective), iitpcvgrp20 (3rd of 6, Tamil, original culture), and iitpcvgrp19 (1st of 1, Malayalam, Irish perspective). Two further IIT Patna teams participated: iitp\_cv\_3 (Task A and B variants), which framed the task as culture-conditioned visual question answering with a LoRA-adapted Qwen2-VL-2B, and IITP\_CV\_TEAM9 (Task B), using a Neural Decision Tree on CLIP and BERT embeddings~\cite{ccmmd2026}.

\section{Result Analysis}
\label{sec:results}

\textbf{Task A:} Table~\ref{tab:official} lists the official top-10 results~\cite{ccmmd2026}. The \Mone{} Chinese-perspective model reaches 0.886 Macro-F1 on Malayalam, English, and the Chinese original-culture leaderboard, where it ranks 4th of 6 and trails the best entry (0.944) by 0.058. It is the only ranked system for the Chinese perspective on Tamil, Malayalam, and English. Its Tamil score is much lower (0.468), which the organisers attribute to uneven cross-lingual transfer, e.g. meme style, OCR quality, and linguistic distance~\cite{ccmmd2026}. \Mtwo{} is the only ranked system for the Indian perspective on Chinese memes (0.529).

\textbf{Task B:} On the English leaderboard, IITP\_CV11 achieves 0.717 overall Macro-F1 (0.710 Indian, 0.723 Chinese perspective), ranking 8th of 17 (Fig.~\ref{fig:enbar}), 0.086 below the best (0.803). English was harder than Malayalam and Chinese, with small margins~\cite{ccmmd2026}.

\textbf{Discussion:} The organisers group \Mone{} with the dual-encoder fusion systems and \Mtwo{} with the culture-aware systems~\cite{ccmmd2026}. On Task A, the \Mone{} gated-fusion model trained directly on the target-perspective labels generalises well to the test sets, while \Mtwo{}'s cross-lingual proxy set for the Chinese partition yields a lower 0.529 on the Indian perspective, consistent with the donor--target domain mismatch and the lower misogyny rate assigned by Indian annotators to Chinese memes (19.6\% versus 29.4\% for the source labels, Table~\ref{tab:data}). However, without controlled ablations, the gains cannot be attributed to individual components.

\section{Conclusion}
\label{sec:conclusion}

We presented two IIT Patna entries in the ICMI~2026 CC-MMD Grand Challenge: \Mone{}, with a gated-fusion model for Task A and three jointly trained cultural-perspective heads for Task B (IITP\_CV11), and \Mtwo{}, with a culture-conditioned head and cross-lingual transfer for the Chinese partition. \Mone{} ranks 4th of 6 on Chinese (original culture) in Task A, IITP\_CV11 ranks 8th of 17 on English Task B, and both teams rank 1st on their remaining Task A leaderboards. The results show the effectiveness of culture-conditioned multimodal models.

\textbf{Acknowledgment:}
The organizers of the ICMI 2026 CC-MMD Grand Challenge and the Aryabhatta Supercomputing Centre (ASC), IIT Patna, established under NSM, Govt. of India, for providing computational resources, are gratefully acknowledged.

\balance

{\footnotesize
\setlength{\bibsep}{0pt}
\bibliographystyle{IEEEtran}
\bibliography{refs}
}

\balance

\end{document}